%% file: main.tex
\pdfoutput=1
\documentclass[11pt, logo, onecolumn, copyright, colorlinks=true, allcolors=blue]{nvidia_tech_report}

\input{common/macros}
\input{sections/title}

\title{\papertitle}
\author{Cole Hawkins, Tijmen Blankevoort \\ \textbf{NVIDIA} \\ \texttt{\{chawkins, tblankevoort\}@nvidia.com}}

\begin{document}
\begin{abstract}\input{sections/abstract}
\end{abstract}
\maketitle

\input{sections/body}

\bibliographystyle{unsrt}
\bibliography{refs}

\appendix
\input{appendix/appendix}

\end{document}

%% file: sections/title.tex
\newcommand{\papertitle}{End-to-End Scaling Ladders \newline via Item-Response Scaling Laws}
\newcommand{\paperrunningtitle}{End-to-End Scaling Ladders}

%% file: sections/abstract.tex
Scaling ladders provide a strong methodology for hill-climbing in pretraining but are uncommon in post-training. This is a major development efficiency challenge as relative post-training compute allocations grow and base model sizes increase. Inspired by observational scaling laws~\citep{ruan2024observational} and Item Response Scaling Laws~\citep{truong2026irsl}, we pretrain and post-train a ladder of \ladderModelsUsed{} models at \ladderSizesWord{} sizes and fit item-response capabilities~\citep{reckase2009mirt} to their answers on \auditKeptCount{} benchmarks. From 470M to 8B, we observe that latent capability is log-linear in compute. When fitting held-out models' benchmark scores, item-response capability estimation reduces mean absolute error \lnkBpbOverIrtLo{}--\lnkBpbOverIrtHi$\times$ relative to the best bits-per-byte (BpB) link function. More importantly, scaling ladders based on latent capability enable us to measure post-training effects across scales, which base-model BpB cannot. For instance, SFT+GRPO acts as a \rlMultSft$\times$ compute multiplier over SFT alone.

%% file: sections/body.tex
\input{sections/introduction}%
\FloatBarrier
\input{sections/formulation}\FloatBarrier
\input{sections/setup}\FloatBarrier
\input{sections/capability_prediction}
\input{sections/benchmark_design}
\input{sections/future_directions}\FloatBarrier

%% file: sections/introduction.tex
\section{Introduction}

Scaling ladder ablations~\citep{xiao2024rethinking} are standard during the pretraining stage of foundation model development but uncommon during the post-training stage. In pretraining, predictive scaling can reliably forecast bits-per-byte from small ladders using $300\times$ to $10{,}000\times$ less compute than the target run~\citep{gadre2025language,deepseekai2024llm,openai2023gpt4}. However, models with the same pretraining loss can differ in downstream accuracy~\citep{liu2023same,mistral2026large4}. For instance, during recent development of Mistral Large 4, architectural variants which performed equally well on language-modeling loss scored up to 10\% differently on agentic coding tasks after midtraining~\citep{mistral2026large4}. Downstream task scores are harder to extrapolate due to thresholding effects and large changes in signal-to-noise ratio across compute scales~\citep{schaeffer2023mirage,schaeffer2024elusive}. We note recent work in end-to-end scaling targets aggregate pass@1 and shows approximate log-linear scaling across a similar compute range of slightly more than two orders of magnitude~\citep{cai2026endtoend}. In post-training, generative pass/fail evaluations of fixed, frontier-level difficulty are informative only at high compute: small models score near 0 on them, which leaves nothing to forecast from.

To address these challenges in capability forecasting, we apply Item Response Scaling Laws~\citep{truong2026irsl} to post-trained models by modeling per-item scores in $[0,1]$ as a response to latent model capabilities and to each item's latent slope and difficulty. We demonstrate that latent capabilities scale log-linearly with both model size and training tokens, so ladder comparisons can be used to estimate both pre-training and post-training treatment effects on final models across scales.

Section~\ref{sec:irt background} reviews Item Response Theory and Item Response Scaling Laws. Section~\ref{sec:setup} describes our scaling ladder (Section~\ref{sec:ladder}) and the evaluation suite (Section~\ref{sec:evaluation}). Section~\ref{sec:e2e} fits capability as a function of model size and training tokens on \ladderModelsInFig{} models from 470M to 8B with tokens-per-parameter values ranging from 40 to 640. In Section~\ref{sec:modeling-extensions} we test functional forms which expand from one capability per model to several, shared across benchmarks. In Section~\ref{sec:bpb-links} we show that per-domain bits-per-byte (BpB) link functions predict per-task accuracy worse than item-response scaling fits, and cannot test post-training interventions. Finally, we compare simple RL post-training interventions on a ladder (Section~\ref{sec:rl}) using our approach. Section~\ref{sec:benchmark-design} provides an overview of the difficulty profiles and scaling suitability of the benchmarks we tested.

The main contribution of this work is the extension of pretraining scaling ladder methodology to the post-training setting. We present an approach based on latent capability scaling~\citep{ruan2024observational,truong2026irsl} and demonstrate that it can be used to characterize end-to-end scaling ladders across training stages.

%% file: sections/formulation.tex
\section{Background and Formulation}\label{sec:irt background}

\input{sections/formulation/irt}
\input{sections/formulation/irsl}

%% file: sections/formulation/irt.tex
\subsection{Item Response Theory}

Item Response Theory (IRT) models the probability that a test taker answers an item correctly as a function of the test taker's ability and the item's difficulty~\citep{rasch1960probabilistic}. We index models by $m=1,\dots,\nummodels$ and evaluation units by $i=1,\dots,\numitems$, where a unit can be a single item or a whole benchmark, and model scores $\score_{mi}\in[0,1]$ are pass/fail or partial credit with a Bernoulli likelihood. With one capability $\capability_m\in\R$ per model, the two-parameter logistic model is
\begin{equation}\label{eq:2pl}
  \E[\score_{mi}]=\sigma\big(\slope_i(\capability_m-\difficulty_i)\big),
\end{equation}
where $\sigma(x)=1/(1+e^{-x})$, the difficulty $\difficulty_i$ is the capability at which unit $i$ is passed half the time, and the slope $\slope_i>0$ (called the discrimination in the IRT literature) sets how sharply the unit separates models with capabilities near $\difficulty_i$.

One capability tracks aggregate scores closely in prior work and in our results~\citep{kipnis2025metabench}. The model must also capture that a treatment may affect only some groups of evaluations. For example, more code data may positively impact coding capabilities more than chat capabilities. Prior work finds that language models have several distinct latent capabilities~\citep{burnell2023revealing,ruan2024observational}. Multidimensional IRT~\citep{reckase2009mirt,chalmers2012mirt} has already been used to predict language model performance on held-out tasks~\citep{krumdick2026costefficient}. Multi-dimensional IRT gives each model $\numcapabilities$ capabilities $\capvec_m\in\R^{\numcapabilities}$ and each unit one slope per capability, $\slopevec_i\in\R^{\numcapabilities}$, and one difficulty $\difficulty_i$, and generalizes Equation~\ref{eq:2pl} to
\begin{equation}\label{eq:mirt}
  \E[\score_{mi}]=f(\capvec_m,\slopevec_i,\difficulty_i)=\sigma\big(\langle\slopevec_i,\capvec_m\rangle-\difficulty_i\big),
\end{equation}
which is equivalent to Equation~\ref{eq:2pl} at $\numcapabilities=1$, with the slope folded into the difficulty ($\slope_i\difficulty_i$ there is $\difficulty_i$ here). We vary $\numcapabilities$ in Section~\ref{sec:modeling-extensions}.

%% file: sections/formulation/irsl.tex
\subsection{Scaling Laws and Item-Response Theory}

Prior work has shown that latent capabilities scale linearly in log-compute within a model family. Observational Scaling Laws~\citep{ruan2024observational} report one line per capability, $\capability_{mk}\approx\alpha_k+\beta_k\log_2 C_m$, for benchmark-derived capabilities within a model family, where $C_m$ is the compute used to train model $m$. Item Response Scaling Laws (IRSL)~\citep{truong2026irsl} find similar trends for one capability, estimated from a few questions per benchmark. Other methods also predict benchmark scores through latent capability estimation~\citep{maiapolo2025sloth,cai2025latent}. Our fits use only the traditional Bernoulli likelihood for item responses, not Beta-IRT~\citep{truong2026irsl}, which is a promising technique for reducing evaluation costs.

%% file: sections/setup.tex
\section{Scaling Ladder and Evaluation Setup}\label{sec:setup}

\input{sections/setup/ladder}%
\input{sections/setup/evaluation}%

%% file: sections/setup/ladder.tex
\subsection{Ladder Description}\label{sec:ladder}

Our ladder models use Gated Delta Product (GDP)~\citep{siems2025deltaproduct,yang2024gated} and global attention layers at a 3:1 ratio. The ladder has \ladderModelsUsed{} models at \ladderSizesWord{} sizes: \ladderModelsBySize. We often reference ladder models through the label size@TPP (tokens per parameter), for example 470M@40. Every model is pretrained in two phases using data from the Nemotron~3 Ultra~\citep{nvidia2026nemotron3ultra} corpus. We use 3 training stages (pretrain/SFT/RL) and two pretraining data phases to validate that our observations hold in a realistic multi-stage end-to-end setting. For pretraining data we use the Nemotron~3 Ultra phase one blend for the first \ladderPhaseOnePct\% of training, then the Nemotron~3 Ultra phase two blend data. Every model then gets supervised fine-tuning (SFT) on one mix of SFT text taken from the Nemotron 3.5~\citep{nvidia2026nemotron35} SFT corpus. We perform SFT training for \ladderSftSharePct\% of a model's pretraining token count (\ladderSftTppAtForty{} tokens per parameter for a model pretrained at \ladderSftTppBase).

\begin{table}[!htbp]
\centering
\caption{Pretraining blends by training phase and category. The pretraining run splits (\ladderPhaseOnePct\%, \ladderPhaseTwoPct\%) across phases 1 and 2.}
\small
\setlength{\tabcolsep}{4pt}
\input{tables/ladder_pretrain_mix}
\end{table}

All models share a tokenizer with 262k entries. Parameter count $N$ includes every parameter including the tied embedding tables. Pretraining uses Muon for hidden layers together with AdamW while SFT uses AdamW alone. Our peak learning rate follows $\eta = 2.98\times10^{-3}\,(N_{\mathrm{non\text{-}emb}}/10^{9})^{-0.523}\,\allowbreak\mathrm{TPP}^{-0.204}\,\allowbreak(B/768)^{0.581}$, and the global batch is $B = 128\,\mathrm{round}\big(2\,(d/1536)^{3/2}\big)$ sequences, where $N_{\mathrm{non\text{-}emb}}$ is $N$ without the embedding parameters and $d$ the model width. SFT's peak learning rate is $1/\ladderSftLrRatio$ of the model's pretraining peak LR, which we selected as a conservative choice without HPO to reduce the risk of unstable training. Sequence length is 8,192 during pretraining and 128K during SFT.

We count the compute of a model with $N$ parameters, $D$ pretraining tokens and $D^{\mathrm{SFT}}$ SFT tokens as $C=6N(D+D^{\mathrm{SFT}})$ training FLOPs, since SFT adds \ladderSftSharePct\% of the pretraining tokens; this $C$ is the x axis of Figure~\ref{fig:tokenizer-in-out}. Every scaling fit is in $N$ and $D+D^{\mathrm{SFT}}$, except the base-model BpB fit, which is in $N$ and $D$; the size@TPP labels count pretraining tokens only. For RL training (Section~\ref{sec:rl}) we measure policy model forward/backward together with completed rollouts and accepted GRPO groups. This leaves out the compute spent generating uninformative GRPO groups. We make this decision to avoid potential confounders from poor reward design or poor prompt selection, but believe it is a valuable area of further study.

%% file: tables/ladder_pretrain_mix.tex
\begin{tabular}{lrrr}
\toprule
Category & Phase 1 & Phase 2 & Whole run \\
\midrule
English web crawl, synthetic & 30.6 & 24.2 & 28.7 \\
English web crawl & 21.9 & 13.6 & 19.4 \\
Code & 15.4 & 16.2 & 15.6 \\
SFT-style data & 5.7 & 12.6 & 7.8 \\
Books, papers and PDFs & 4.1 & 14.8 & 7.3 \\
Task data & 7.4 & 1.0 & 5.5 \\
Math & 5.4 & 5.6 & 5.5 \\
Non-English & 5.1 & 5.1 & 5.1 \\
STEM and domain data & 2.1 & 4.3 & 2.8 \\
Translated web crawl & 1.5 & 2.0 & 1.6 \\
English Wikipedia & 0.6 & 0.6 & 0.6 \\
\bottomrule
\end{tabular}

%% file: sections/setup/evaluation.tex
\subsection{Evaluation Suite}\label{sec:evaluation}

We score \auditBenchmarks{} benchmarks: GSM8K~\citep{cobbe2021gsm8k}, GSM-Plus~\citep{li2024gsmplus} and MGSM~\citep{shi2022mgsm} (grade-school math); MATH-500~\citep{lightman2023verify}, the rest of the MATH test set~\citep{hendrycks2021math} and PolyMath~\citep{wang2025polymath} (competition math); HumanEval+ and MBPP+~\citep{liu2023evalplus,chen2021evaluating,austin2021program} (code); MMLU-Pro~\citep{wang2024mmlupro}, MMLU-Redux~\citep{gema2024mmluredux}, SuperGPQA~\citep{mapteam2025supergpqa} and ARC-Challenge~\citep{clark2018arc} (multiple choice); IFEval~\citep{zhou2023ifeval} and InverseIFEval~\citep{zhang2025inverseifeval} (instruction following); RoleMRC~\citep{lu2025rolemrc} (role-play); and StructEval-T~\citep{yang2025structeval} (structured output). Table~\ref{tab:audit-benchmarks} gives each benchmark's items, \auditItemsScored{} in all. The audit for malformed items described in Section~\ref{sec:auditing} removes \auditItemsRemoved{} of the \auditItemsScored{} items before fitting.

Every model is scored with thinking on except for the 5 Qwen and SmolLM models which have no thinking mode. We take recommended temperature and top-$p$ for public models and use $T=\evalLadderTemperature{}$ and $p=\evalLadderTopP{}$ for our ladder. The generation cap is \evalRerunTokens{} tokens, and run-on past that limit counts as a task failure. MMLU-Redux is \evalReduxShots-shot and every other benchmark 0-shot. We use a \evalJudgeSize{} \evalJudgeFamily{} model with thinking on to grade RoleMRC and InverseIFEval.

We score \evalModels{} models: our \evalLadderModels{} ladder models and \evalPublicModels{} public instruct models, \evalPublicFamilies.

%% file: sections/capability_prediction.tex
\section{Capability Fitting Across Sizes and Training Horizons}\label{sec:e2e}

In this section we fit item-response models to estimate capability and then we identify patterns in capability scores across scales. More specifically, we fit the models from Equation~\ref{eq:mirt} on the post-trained scaling ladder from Section~\ref{sec:ladder} using the evals described in Section~\ref{sec:evaluation}. First we test which scaling fit in model size and training tokens describes the estimated capabilities after post-training. Then we move from one latent capability per model, as in IRSL, to several latent capabilities in Section~\ref{sec:modeling-extensions}. In Section~\ref{sec:bpb-links} we compare our approach against two-step BpB link functions. Then we demonstrate an application of our ladder formulation through the RL post-training stage in Section~\ref{sec:rl}. Finally, we show how the proposed approach enables us to estimate the training compute needed for our 8B ladder model to match aggregate public model capabilities in Section~\ref{sec:applications}. Throughout the section each single-capability index is anchored with \ladderAnchorZero{} at 0 and \ladderAnchorOne{} at 1. The single-capability index and its scaling fits use \auditKeptCount{} of the \auditBenchmarks{} benchmarks, all but MMLU-Redux, which Section~\ref{sec:benchmark-design} leaves out.
\input{sections/capability_prediction/single_capability}\FloatBarrier
\input{sections/capability_prediction/multi_capability}\FloatBarrier
\input{sections/capability_prediction/bpb_links}%
\FloatBarrier
\input{sections/capability_prediction/rl_hpo}%
\FloatBarrier
\input{sections/capability_prediction/applications}

%% file: sections/capability_prediction/single_capability.tex
\subsection{Single-Capability Fitting Outcomes}\label{sec:capability-ladder}

\begin{figure*}[!htbp]
\centering
\includegraphics[width=\textwidth]{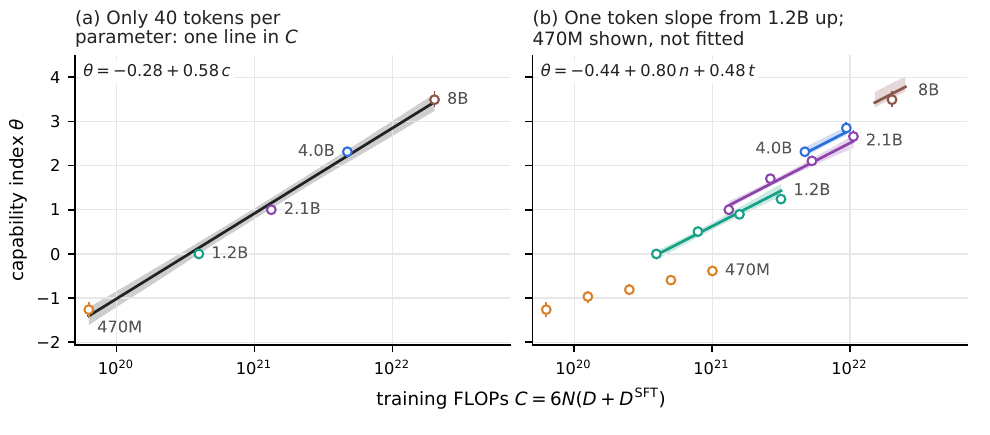}
\caption{Scaling fits capture model capabilities (rings, and lines with 90\% bars) across a \ladderFlopsRatio$\times$ range of training compute. In (a), one line in training compute fits the \ladderTppModels{} models at \ladderTppValue{} tokens per parameter, with a 90\% residual-bootstrap band. In (b), one token slope fits the models from 1.2B up; the 470M models are shown but not fitted. }
\label{fig:tokenizer-in-out}
\end{figure*}

First, we perform an unconstrained fit to estimate the latent capabilities ${\theta_m}$ of our ladder models. Then we show two scaling fits which demonstrate consistent scaling of latent model capability in Figure~\ref{fig:tokenizer-in-out}. First we demonstrate consistent log-linear downstream capability scaling with respect to training compute for a 470M to 8B ladder trained at \ladderTppValue{} tokens per parameter during pretraining and \ladderSftTppAtForty{} during SFT. In Figure~\ref{fig:tokenizer-in-out}a we fit the line
\[
\capability=\ladderTppAlpha+\ladderTppBeta\,c
\]
with $c=\log_2(C/C_0)$, $C_0=6\cdot\ladderLawNzero\cdot\ladderLawDzero$. The constant $C_0$ is a reference compute value. This fit has $R^2=\ladderTppRsq$ in-sample and leave-one-out $R^2=\ladderTppLooRsq{}$. Next we consider scaling with respect to training horizon and model size. We fit one training horizon slope to the \ladderTenModels{} models from 1.2B and up. The 470M models are drawn but not fitted because we find their token slopes are outliers, possibly because the embedding tables are \ladderEmbSmallPct\% of their parameters, against \ladderEmbRestPct{} at 1.2B, 2.1B, 4.0B and 8B. With $n=\log_2(N/\ladderLawNzero)$ and $t=\log_2\big((D+D^{\mathrm{SFT}})/(\ladderLawDzero)\big)$, a least squares fit on the latent capabilities of models 1.2B and up gives
\[
\capability=\ladderTenAlpha+\ladderTenBeta\,n+\ladderTenGamma\,t.
\]
We show this fit in Figure~\ref{fig:tokenizer-in-out}b. We speculate that the misfit of the 470M model with respect to training horizon is due to high tokenizer percentage (Figure~\ref{fig:size-slopes}b). 

%% file: sections/capability_prediction/multi_capability.tex
\subsection{Multi-Capability Fitting Outcomes}\label{sec:modeling-extensions}

\begin{figure*}[!htbp]
\centering
\includegraphics[width=0.49\textwidth]{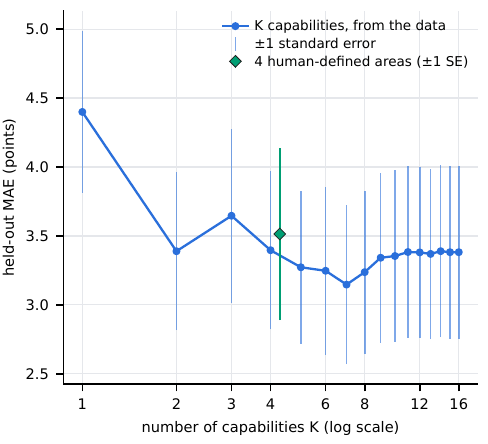}\hfill
\includegraphics[width=0.49\textwidth]{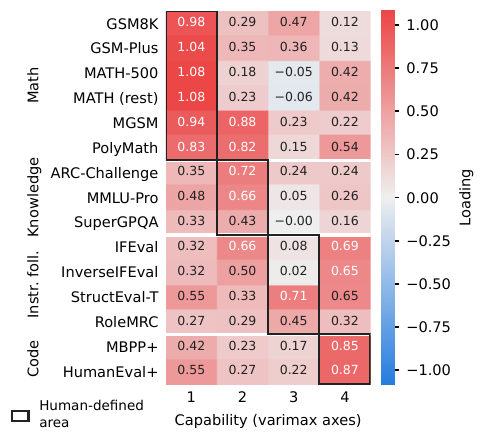}
\caption{Four human-defined areas forecast no better than $K$ capabilities determined by the data, and worse at $K=\kcSepLo$ to \kcSepHi{}. Left: held-out MAE against $K$, leaving each ladder model out in turn. Right: each benchmark's loadings on the $K=\frcAreasK$ capabilities of the untied fit to all \mcModels{} models, on varimax axes; each outline marks a human-defined area on the capability it matches best.}
\label{fig:skills-ablation}
\end{figure*}

\begin{figure*}[!htbp]
\centering
\includegraphics[width=0.49\textwidth]{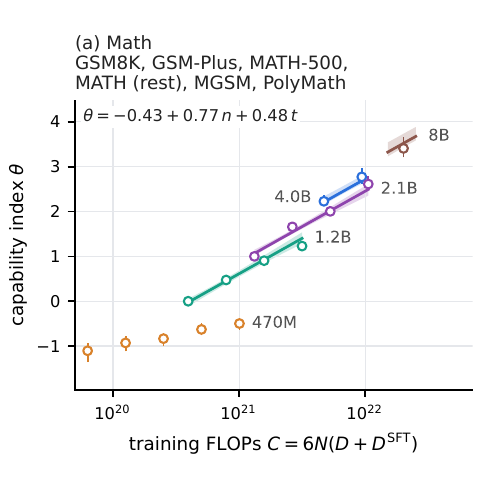}\hfill
\includegraphics[width=0.49\textwidth]{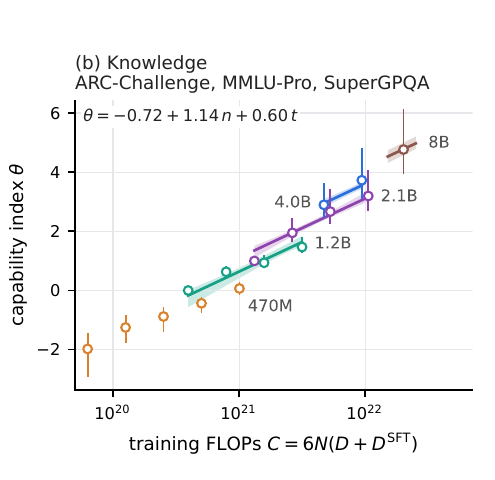}\\[4pt]
\includegraphics[width=0.49\textwidth]{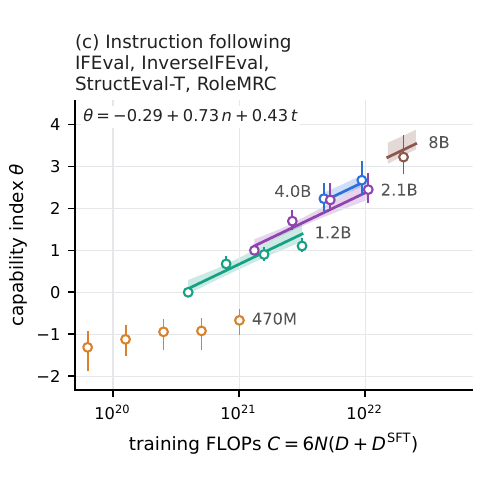}\hfill
\includegraphics[width=0.49\textwidth]{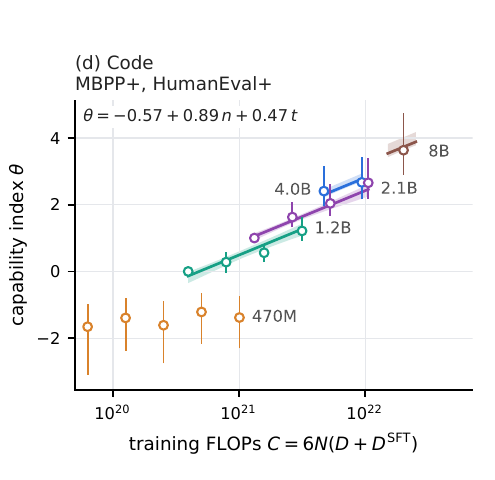}
\caption{Human-defined sub-index capabilities scale log-linearly in training horizon and model size across Math, Knowledge, Instruction-Following, and Code.}
\label{fig:areas-law}
\end{figure*}

A language model can be strong on one kind of task and weak on another, so multi-axis capability measurement is natural~\citep{burnell2023revealing}. We extend the IRSL \citep{truong2026irsl} model to $K$ capabilities shared across either items or benchmarks. We explore two approaches: human-grouped sub-indices like the domain indices of the Epoch Capabilities Index~\citep{epochai2026domaineci}, and data-determined capabilities. In effect we choose between a sparse multidimensional IRT, in which each benchmark loads on one capability, and an unconstrained one, in which the data determine every benchmark's loadings on all $K$ capabilities. Both panels of Figure~\ref{fig:skills-ablation} use the untied fit, in which the capabilities of every ladder and public model are free; a held-out ladder model's capabilities are forecast by a log-linear fit of each capability in log size and log tokens to the other \kcTrainLadder{} ladder models. Our human grouping has four areas: math (GSM8K, GSM-Plus, MATH-500, the rest of MATH, MGSM, PolyMath), knowledge (ARC-Challenge, MMLU-Pro, SuperGPQA), instruction following (IFEval, InverseIFEval, StructEval-T, RoleMRC) and code (MBPP+, HumanEval+). Each area is interpretable and scales reliably in model size and training tokens once past 470M, where some benchmarks are near 0. The leave-one-out $R^2$ ranges from \arlRsqLooMin{} to \arlRsqLooMax{} (Figure~\ref{fig:areas-law}). But the human-grouped subindices describe held-out ladder models' benchmark scores no better than the unconstrained fit: within two standard errors of it at every $K$ from 2 to \kcMaxK{} except $K=\kcSepLo$ to \kcSepHi{}, where they are worse by \kcAreasMaeLo{} to \kcAreasMaeHi{} points of mean absolute error (Figure~\ref{fig:skills-ablation}, left; \frcAreasFourMaeDiff{}\,$\pm$\,\frcAreasFourMaeSe{} points at $K=\frcAreasK$). Figure~\ref{fig:skills-ablation} (right) shows where the $K=\frcAreasK$ data-determined capabilities load.

%% file: sections/capability_prediction/bpb_links.tex
\subsection{Comparison to BpB-Based Forecasting}\label{sec:bpb-links}

\begin{figure*}[!htbp]
\centering
\includegraphics[width=\textwidth]{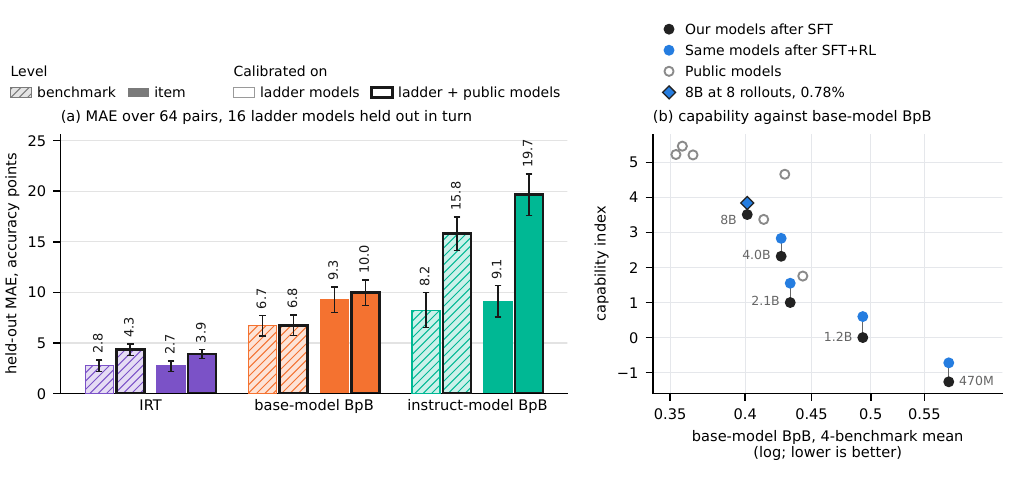}
\caption{IRT outperforms BpB-based methods on estimating held-out benchmark scores. (a) Held-out mean absolute error (MAE) on our ladder models, each of the \lnkHeld{} with base- and instruct-model BpB held out in turn (\lnkPairs{} pairs), $\pm1$ standard error clustered by held-out model. (b) Base model BpB cannot separate models derived from the same base model.}
\label{fig:bpb-mre}\label{fig:bpb-rank}
\end{figure*}

Bits-per-byte (BpB) link functions are a standard alternative to latent capability forecasting~\citep{grattafiori2024llama3,bhagia2024ladders,gadre2025language,chen2024scaling}. Compute predicts bits per byte (BpB) on a corpus for each domain. Then a fitted link maps domain-relevant BpB to task score: a sigmoid~\citep{grattafiori2024llama3,bhagia2024ladders} or, for bits per character on domain corpora, a linear fit~\citep{huang2024compression}. This approach is a special case of Equation~\ref{eq:mirt} with observed rather than latent capabilities. We use one observed capability per domain $h$ with $\capability_{mh}=-\bpb_h(m)$. For each item $i$ we fit a slope $\slope_i$ on its own domain $h(i)$ and a difficulty $\difficulty_i$
\begin{equation}\label{eq:bpb-link}
  \E[\score_{mi}] = \sigma\big(\slope_i\,\capability_{m\,h(i)}-\difficulty_i\big).
\end{equation}
Item Response Scaling Laws (IRSL) \citep{truong2026irsl} compare against this two-step fit on pretraining benchmarks by decision accuracy (their Figure 3). We repeat this comparison with post-trained models, by held-out error, in Figure~\ref{fig:bpb-mre}. When estimating held-out scores, IRT and benchmark-level application of IRT have the lowest average errors, below every BpB forecaster. Appendix~\ref{app:linked-all} details the forecasters and their calibration sets. We also highlight in Figure \ref{fig:bpb-rank} that it is not possible to rank post-training changes to the same base model using BpB. 

%% file: sections/capability_prediction/rl_hpo.tex
\subsection{Usage During RL}\label{sec:rl}

\begin{figure*}[!htbp]
\centering
\includegraphics[width=\textwidth]{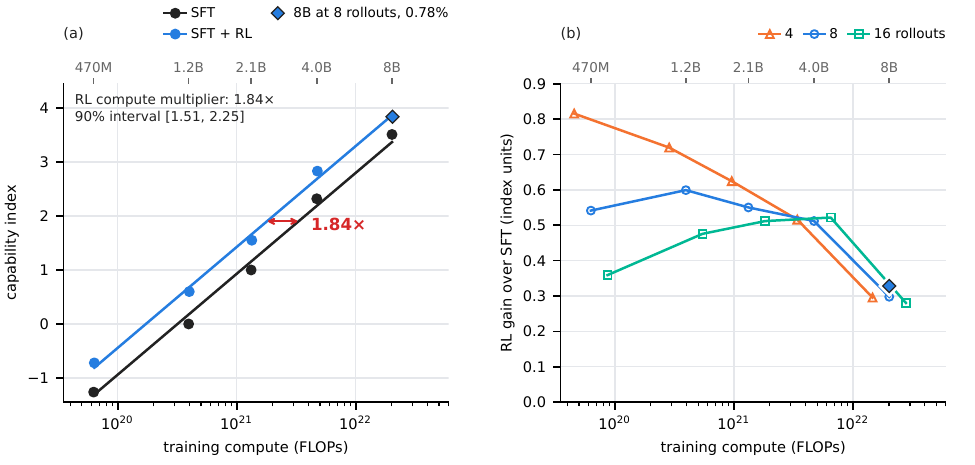}
\caption{RL after SFT raises capability at every size from 470M to 8B; in these single runs, the spread between rollout settings narrows from 470M to 4.0B. (a) 1\% additional RL compute after SFT, except for 8B at 0.78\% due to early-stopping poor RL training, is a \rlMultSft$\times$ compute multiplier across model sizes. (b) RL's gain over SFT for each setting at 1\% of training compute, drawn slightly apart at each size; the diamond is the 8B model of panel a, the 8-rollout save at 0.78\%. Both panels place each size at its SFT model's training compute.}
\label{fig:rl-ladder}
\end{figure*}

The previous sections use SFT models only. Here we use the ladder to compare two post-training applications across scales: running RL after SFT, and sampling 4, 8 or 16 rollouts per prompt. From each SFT ladder model at \ladderTppValue{} tokens per parameter, from 470M to 8B, we run GRPO~\citep{shao2024deepseekmath} for 1\% of its training compute (recipe, data mix and learning rates in Appendix~\ref{app:rl}). RL raises capability at each of these sizes (Figure~\ref{fig:rl-ladder}a): with 8 rollouts per prompt, SFT alone would need \rlMultSft$\times$ the training compute to match it. At 8B, scores on the in-loop validation set declined after 75--85\% of RL training. We therefore selected the 8-rollout save with the best validation score as our 8B RL model, at 0.78\% of training compute instead of 1\%. The best checkpoints of the three 8B rollout settings gain \rlEightBRlGainMin--\rlEightBRlGainMax{} index units over SFT, less than the \rlFcGainMin--\rlFcGainMax{} that the fit to the four smaller sizes forecast before the 8B runs. We speculate that under a stronger, more consistent RL recipe the gains over the SFT checkpoint would have been more robust across model scales. Our proposed scaling target of an ECI-style~\citep{epochai2026domaineci} latent capability metric shows promise as a suitable metric for HPO trends across scales in Figure~\ref{fig:rl-ladder}b: from 470M to 4.0B, the 8 rollouts per prompt we use in panel a give the most consistent gain across scales. However thorough parameterization of an RL ladder for consistent scaling remains a major open question. Latent capability scores give a single target for post-training scaling which can be used for compute optimality across stages and to tune hyperparameters during RL.

%% file: sections/capability_prediction/applications.tex
\subsection{Illustration: Compute to Reach a Public Model}\label{sec:applications}

\begin{figure*}[!htbp]
\centering
\includegraphics[width=0.85\textwidth]{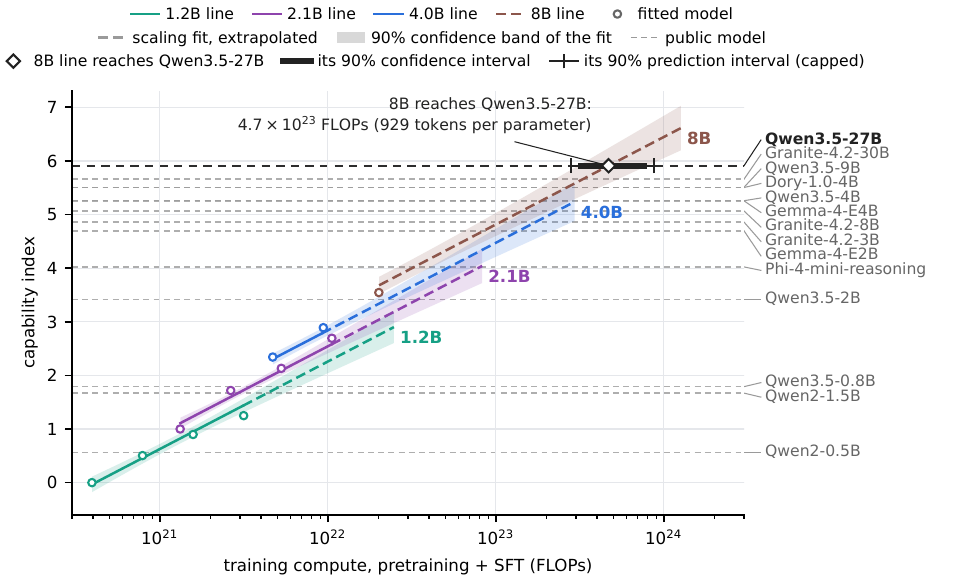}
\caption{Illustrative forecast on \fcBenchmarks{} of our benchmarks only: an 8B ladder model reaches \appTarget{} at about $\appFlops$ training FLOPs.}
\label{fig:applications}
\end{figure*}

Scaling fits enable us to map capability targets into training budgets. We re-use the prior capability fit from Section~\ref{sec:capability-ladder} on the eleven ladder models from 1.2B up. On this set of benchmarks, we forecast that an 8B ladder model will reach \appTarget{} scores at \appTpp{} tokens per parameter, about $\appFlops$ training FLOPs (Figure~\ref{fig:applications}; 90\% prediction interval $\appFlopsPiLo$ to $\appFlopsPiHi$). This is not a claim about exceeding \appTarget{} model quality across all capabilities, only on the \fcBenchmarks{} benchmarks used to construct the index. For instance, none of them tests agentic coding, where \appTarget{} is strong and widely used.

%% file: sections/benchmark_design.tex
\section{Benchmark Selection and Item Auditing}\label{sec:benchmark-design}

\input{sections/benchmark_design/auditing}

%% file: sections/benchmark_design/auditing.tex
\label{sec:auditing}%

\begin{table*}[!t]
\centering
\caption{Leaving out MMLU-Redux helps the index most; the other \auditKeptCount{} benchmarks are kept. Benchmarks ranked by the change in the held-out error of the scaling fit from 1.2B up when each is left out of the index. Negative means the index predicts better without it. $\Delta$ MAE: the same for the score forecasts of the other benchmarks, in points; $\pm1$ standard error. Drop: items removed by the item audit. Item slope: 10th to 90th percentile over items, and Bench.: one slope per benchmark, both fitted on all \auditUnits{} models, in logits per index unit. Bold: kept.}
\label{tab:audit-benchmarks}
\small
\setlength{\tabcolsep}{5pt}
\input{tables/audit_benchmarks}
\end{table*}

IRT provides a natural way to audit items: an item whose pass rate decreases with increasing model capability is irregular. Our item audit removed \auditItemsRemoved{} of the \auditItemsScored{} items (\auditItemsRemovedPct\%) for a range of reasons including unclear instructions and broken grading. Appendix~\ref{app:audit} lists them by source and reason. 
After auditing items, we also audit benchmarks for inclusion by scoring their impact on index goodness-of-fit through leave-one-out scores. Table~\ref{tab:audit-benchmarks} ranks the benchmarks by the change in the held-out error of the scaling fit from 1.2B up. Any benchmark whose removal reduces fitting error is a candidate for exclusion. MMLU-Redux ranks first: leaving it out lowers the leave-one-out MAE from \auditLooAll{} to \auditLooRedux{} index units, a difference of \auditLooReduxDiff{}, which is \auditLooNextRatio{} times the leave-one-out error incurred by dropping the next benchmark (MMLU-Pro, \auditLooProDiff{}). We exclude MMLU-Redux and keep the other \auditKeptCount{} benchmarks.

\begin{figure*}[!htbp]
\centering
\includegraphics[width=\textwidth]{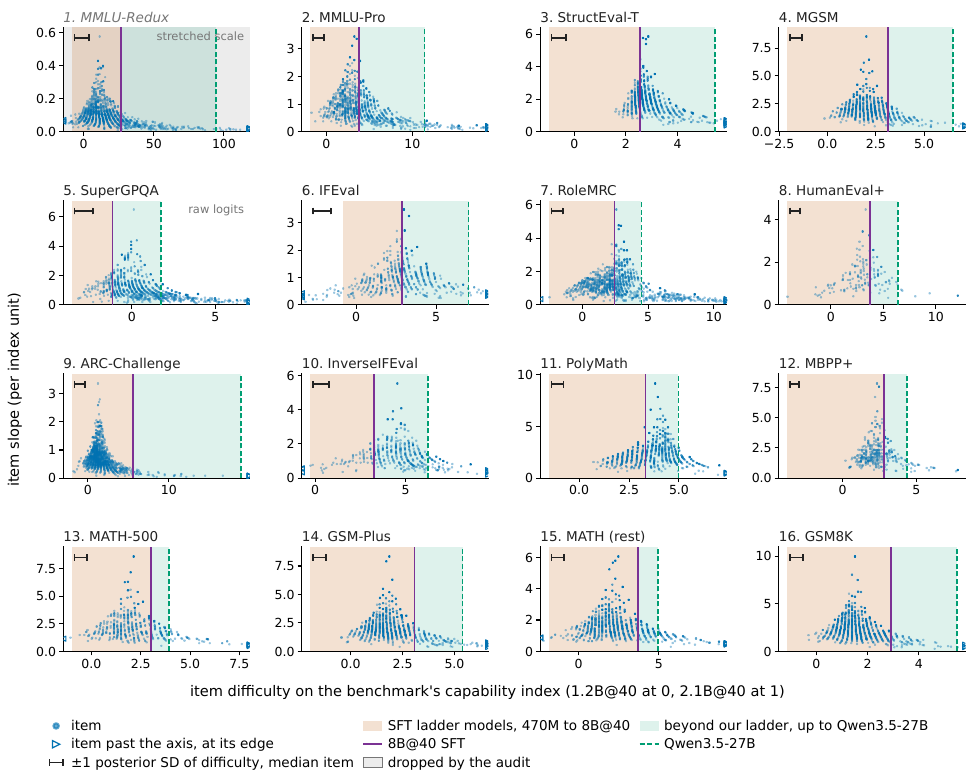}
\caption{Each benchmark's items against the ladder models' capabilities, in the order of Table~\ref{tab:audit-benchmarks}; items whose difficulty falls in the tan range are the ones that tell the ladder models apart, and those in the green range, from 8B@40 up to \appTarget{} (at its capability in the same fit), the ones that tell apart models stronger than our ladder. Each benchmark is fitted alone on all ladder and public models, so the figure is in sample, and the items the audit removed are not shown. MMLU-Redux's scale is stretched by its small step from \ladderAnchorZero{} to \ladderAnchorOne{}; SuperGPQA is in raw logits because its \ladderAnchorOne{} capability is below its \ladderAnchorZero{} one since both models score near zero.}
\label{fig:audit-items}
\end{figure*}

The one-capability index and every fit of Section~\ref{sec:e2e} use only these \auditKeptCount{} benchmarks. We show the per-item difficulty and slope (discriminative power) in Figure~\ref{fig:audit-items}.

%% file: tables/audit_benchmarks.tex
\begin{tabular}{@{}lrrrrrr@{}}
\toprule
 & & & \multicolumn{2}{c}{Slope} & \multicolumn{2}{c}{$\Delta$ held-out error} \\
\cmidrule(lr){4-5}\cmidrule(l){6-7}
Benchmark & Items & Drop & Item 10--90\% & Bench. & Scaling fit & MAE \\
\midrule
MMLU-Redux & 1{,}000 & 21 & 0.33--1.47 & 0.74 & $-0.021 \pm 0.009$ & $-0.01 \pm 0.08$ \\
\textbf{MMLU-Pro} & 1{,}000 & 85 & 0.36--1.78 & 0.86 & $-0.005 \pm 0.002$ & $-0.01 \pm 0.02$ \\
\textbf{StructEval-T} & 950 & 101 & 0.60--1.62 & 1.08 & $-0.003 \pm 0.007$ & $+0.04 \pm 0.04$ \\
\textbf{MGSM} & 1{,}000 & 158 & 0.79--2.33 & 1.47 & $-0.003 \pm 0.003$ & $-0.05 \pm 0.03$ \\
\textbf{SuperGPQA} & 1{,}000 & 131 & 0.25--1.33 & 0.59 & $-0.002 \pm 0.002$ & $+0.01 \pm 0.02$ \\
\textbf{IFEval} & 538 & 9 & 0.39--1.45 & 0.83 & $-0.002 \pm 0.001$ & $+0.02 \pm 0.04$ \\
\textbf{RoleMRC} & 1{,}000 & 35 & 0.26--1.29 & 0.65 & $-0.001 \pm 0.004$ & $0.00 \pm 0.03$ \\
\textbf{HumanEval+} & 164 & 3 & 0.52--1.97 & 1.07 & $0.000 \pm 0.001$ & $+0.01 \pm 0.01$ \\
\textbf{ARC-Challenge} & 1{,}000 & 12 & 0.44--1.40 & 0.79 & $0.000 \pm 0.003$ & $-0.01 \pm 0.01$ \\
\textbf{InverseIFEval} & 506 & 37 & 0.39--1.49 & 0.86 & $+0.001 \pm 0.001$ & $+0.02 \pm 0.02$ \\
\textbf{PolyMath} & 1{,}000 & 81 & 0.67--2.14 & 1.49 & $+0.001 \pm 0.002$ & $0.00 \pm 0.02$ \\
\textbf{MBPP+} & 378 & 47 & 0.44--1.63 & 0.84 & $+0.001 \pm 0.001$ & $+0.02 \pm 0.03$ \\
\textbf{MATH-500} & 500 & 1 & 0.65--1.97 & 1.30 & $+0.005 \pm 0.002$ & $-0.02 \pm 0.02$ \\
\textbf{GSM-Plus} & 1{,}000 & 64 & 0.71--2.14 & 1.37 & $+0.007 \pm 0.005$ & $-0.03 \pm 0.05$ \\
\textbf{MATH (rest)} & 1{,}000 & 2 & 0.67--1.98 & 1.33 & $+0.009 \pm 0.005$ & $-0.01 \pm 0.05$ \\
\textbf{GSM8K} & 1{,}000 & 26 & 0.73--2.09 & 1.35 & $+0.017 \pm 0.009$ & $-0.03 \pm 0.05$ \\
\midrule
All & 13{,}036 & 813 & & & & \\
\bottomrule
\end{tabular}

%% file: sections/future_directions.tex
\section{Limitations and Future Directions}

\paragraph{Limitations} Our results only cover a moderate compute range of \ladderFlopsRatio$\times$, and pretraining scaling laws commonly aim for an extrapolation range of $1{,}000\times$ to $10{,}000\times$. Our benchmarks are short math, code, multiple-choice and instruction-following tasks; we did not evaluate agentic or long-horizon tasks, on which we expect models at this scale to score near zero. Therefore scaling up ladder model capability and evaluating on multi-turn tasks is a promising future direction.

\paragraph{Future Directions} \emph{Post-training ladder design.} We scaled the RL learning rate and batch size using short scaling studies with our aggregate capability target. Extension to fully parameterized RL ladders is an open question. Using IRT capability as the scaling target, one could run RL studies of how hyperparameters and prompt selection should change with scale. 
\emph{Benchmarks and items built for forecasting.} Hinting \cite{vanadrichem2026hinted} and programmatic generators such as GSM-Infinite~\citep{zhou2025gsminfinite} are two ways of controlling per-item difficulty. Better measures of item difficulty, and generators that control it, would likely make scaling recipes easier to develop. \emph{Revisiting past conclusions.} Choices made at one post-training scale, or judged only by loss or BpB at one training stage, can be retested across training stages at several scales.

%% file: appendix/appendix.tex
\input{appendix/single_capability_details}
\input{appendix/capability_details}
\input{appendix/linked_all_models}\clearpage %
\input{appendix/audit_details}%
\input{appendix/rl_details}

%% file: appendix/single_capability_details.tex
\section{More Fitting Information}

\begin{figure}[!htbp]
\centering
\includegraphics[width=0.85\linewidth]{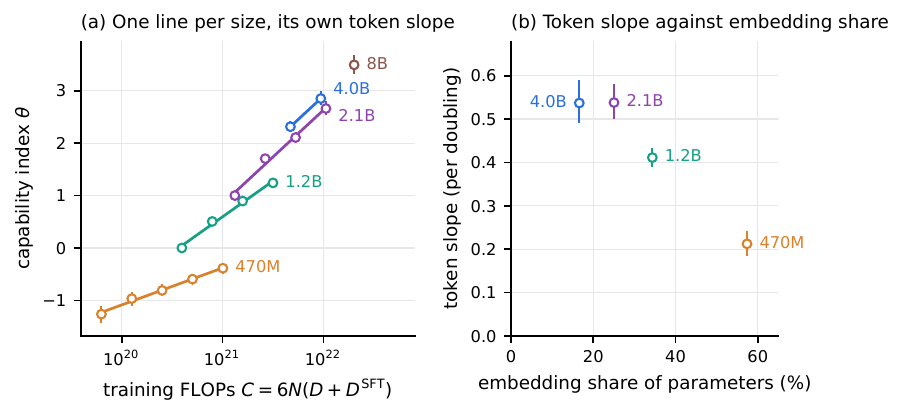}%
\caption{The token slope is lowest at 470M, where the embedding share is largest. (a) Each size fitted with its own line in $\log_2(D+D^{\mathrm{SFT}})$; 8B is one model. (b) Bars: 90\% intervals over item resamples.}
\label{fig:size-slopes}
\end{figure}

The token slope varies with model size (Figure~\ref{fig:size-slopes}a). The tied embedding table is large at 470M: \ladderEmbSmallPct\% of the parameters, against \ladderEmbRestPct{} from 1.2B to 8B (Figure~\ref{fig:size-slopes}b).

%% file: appendix/capability_details.tex
\section{Multi-Capability Fitting Details}

We fit all \mcModels{} models (\mcLadderModels{} ladder models and \mcPublic{} public models) on the \auditKeptCount{} benchmarks of the index. Each of the \pfLadderModels{} ladder models is held out in turn with all of its answers, the rest is refitted, and the held-out model's score on each benchmark is forecast from its size and tokens. For each of the four areas, we fit the one-capability model to the items of that area's benchmarks only, and each benchmark is forecast by its own area's fit. We report the mean relative error (MRE) and mean absolute error (MAE, in score points) over the \kcPairs{} (model, benchmark) pairs with actual score at least \ablObsMinPct\%. Standard errors are clustered by held-out model. Differences between forecasters are computed on the same (model, benchmark) pairs (Table~\ref{tab:forecasters}). Every item-response fit converged; for $K\ge2$, each fold was also restarted from the other folds' optima and from its own fits at the neighbouring $K$, and its fit is the lowest objective of all its starts.

\begin{table}[!htbp]
\centering
\caption{The four human-defined areas forecast better than one capability and no better than four capabilities determined by the data ($K=\frcAreasK$); Figure~\ref{fig:skills-ablation} compares them with every $K$. Held-out error, $\pm1$ standard error. The last two rows are differences on the same pairs.}
\label{tab:forecasters}
\small
\setlength{\tabcolsep}{4pt}
\input{tables/forecasters}
\end{table}

%% file: tables/forecasters.tex
\begin{tabular}{@{}lcc@{}}
\toprule
Forecaster & MAE (points) & MRE (\%) \\
\midrule
One capability & \frcOneMae{}\,$\pm$\,\frcOneMaeSe{} & \frcOneMre{}\,$\pm$\,\frcOneMreSe{} \\
Four human areas & \frcAreasMae{}\,$\pm$\,\frcAreasMaeSe{} & \frcAreasMre{}\,$\pm$\,\frcAreasMreSe{} \\
$K=\frcAreasK$ capabilities & \frcFourMae{}\,$\pm$\,\frcFourMaeSe{} & \frcFourMre{}\,$\pm$\,\frcFourMreSe{} \\
\midrule
Areas $-$ one capability, paired & $\frcAreasOneMaeDiff$\,$\pm$\,\frcAreasOneMaeSe{} & $\frcAreasOneMreDiff$\,$\pm$\,\frcAreasOneMreSe{} \\
Areas $-$ ($K=\frcAreasK$), paired & $\frcAreasFourMaeDiff$\,$\pm$\,\frcAreasFourMaeSe{} & $\frcAreasFourMreDiff$\,$\pm$\,\frcAreasFourMreSe{} \\
\bottomrule
\end{tabular}

%% file: appendix/linked_all_models.tex
\section{Linked Forecasting Approaches with All Models Included}\label{app:linked-all}

For each held-out ladder model, Figure~\ref{fig:bpb-mre}a calibrates every forecaster twice: on the other \lnkFitLadder{} ladder models only, and on those and the \lnkPublic{} public models with both BpB measurements. Granite~4.2's base-model BpB is left out: it was measured on Granite~4.1 base checkpoints, whose tokenizer maps the chat-template tokens to padding and end-of-text. IRT gives each model one capability across GSM8K, MATH-500, MBPP+ and HumanEval+, linear in $\log_2 N$ and $\log_2(D+D^{\mathrm{SFT}})$ on the ladder and free on public models, and fits the items; benchmark-level IRT fits each benchmark's total score instead. Base-model and instruct-model BpB are the BpB of each benchmark's reference solutions under a model's pretrained (base) or fine-tuned (instruct) checkpoint. Equation~\ref{eq:bpb-link} maps each item's own BpB to that item. The benchmark-level forms map the BpB of all the benchmark's reference solutions to its accuracy through one sigmoid. A held-out model's BpB comes from a least-squares fit, linear in the same two terms, on the ladder models of the calibration set. At the item level every item has its own slope $\slope_i$ and difficulty $\difficulty_i$ (Equation~\ref{eq:mirt} with $\numcapabilities=1$), under a weak prior, $\ln\slope_i\sim\mathcal N(0,1)$ and $\difficulty_i/\slope_i\sim\mathcal N(0,3^2)$.

IRT pools the four benchmarks and the BpB forecasters do not. Single-benchmark IRT (Table~\ref{tab:linked-all}) is within \lnkSingleMax{} points of the cross-benchmark form on ladder models only, and below it by $\lnkSingleAll\pm\lnkSingleAllSe$ on ladder and public models, where it leaves out SmolLM-135M on MATH-500 and SmolLM-360M on GSM8K and MATH-500, which pass none of those items.

\begin{table}[!htbp]
\centering
\caption{IRT and benchmark-level IRT have the lowest error under both calibrations of Figure~\ref{fig:bpb-mre}a. Held-out MAE in accuracy points on our ladder models, over \lnkPairs{} pairs, $\pm1$ standard error clustered by held-out model. Models: ladder and public models a forecaster is calibrated on. Separated: share of items in the separation regime, where the likelihood alone has no finite optimum and the prior sets the fit; Slope SD: standard deviation of $\ln\slope_i$; both averaged over the held-out models. The lower blocks refit with a wider prior on $\ln\slope_i$, with one slope per benchmark and a difficulty per item, and with IRT fitted to one benchmark at a time. The larger calibration sets add the public models with only instruct-model BpB (Qwen3.5-27B, Granite~4.2, Phi-4-mini-reasoning and Dory1.0-4B), \lnkPublicLarger{} public models in all, to IRT, benchmark-level IRT and the instruct-model BpB forecasters.}
\label{tab:linked-all}
\small
\setlength{\tabcolsep}{4pt}
\input{tables/linked_all}
\end{table}

%% file: tables/linked_all.tex
\begin{tabular}{@{}lcrrr@{}}
\toprule
Forecaster & Models & MAE & Separated & Slope SD \\
\midrule
\multicolumn{5}{@{}l}{\emph{Figure~\ref{fig:bpb-mre}a}} \\
Benchmark-level IRT & 15/0 & 2.8\,$\pm$\,0.5 & -- & -- \\
 & 15/11 & 4.3\,$\pm$\,0.6 & -- & -- \\
IRT & 15/0 & 2.7\,$\pm$\,0.5 & 39\% & 0.46 \\
 & 15/11 & 3.9\,$\pm$\,0.5 & 17\% & 0.49 \\
Benchmark-level base-model BpB & 15/0 & 6.7\,$\pm$\,1.0 & -- & -- \\
 & 15/11 & 6.8\,$\pm$\,1.0 & -- & -- \\
Base-model BpB & 15/0 & 9.3\,$\pm$\,1.3 & 20\% & 0.51 \\
 & 15/11 & 10.0\,$\pm$\,1.3 & 5\% & 0.47 \\
Benchmark-level instruct-model BpB & 15/0 & 8.2\,$\pm$\,1.7 & -- & -- \\
 & 15/11 & 15.8\,$\pm$\,1.7 & -- & -- \\
Instruct-model BpB & 15/0 & 9.1\,$\pm$\,1.5 & 21\% & 0.53 \\
 & 15/11 & 19.7\,$\pm$\,2.1 & 5\% & 0.54 \\
\multicolumn{5}{@{}l}{\emph{Larger calibration sets}} \\
Benchmark-level IRT & 15/17 & 4.4\,$\pm$\,0.6 & -- & -- \\
IRT & 15/17 & 3.9\,$\pm$\,0.5 & 12\% & 0.48 \\
Benchmark-level instruct-model BpB & 15/17 & 26.5\,$\pm$\,3.3 & -- & -- \\
Instruct-model BpB & 15/17 & 25.2\,$\pm$\,3.0 & 3\% & 0.52 \\
\multicolumn{5}{@{}l}{\emph{Wider prior: $\ln$ slope $\sim\mathcal N(0,2^2)$}} \\
IRT & 15/0 & 2.5\,$\pm$\,0.4 & 39\% & 0.82 \\
 & 15/11 & 3.7\,$\pm$\,0.4 & 17\% & 0.76 \\
Base-model BpB & 15/0 & 8.7\,$\pm$\,1.2 & 20\% & 0.81 \\
 & 15/11 & 9.7\,$\pm$\,1.2 & 5\% & 0.61 \\
Instruct-model BpB & 15/0 & 8.9\,$\pm$\,1.6 & 21\% & 0.87 \\
 & 15/11 & 20.2\,$\pm$\,2.1 & 5\% & 0.81 \\
\multicolumn{5}{@{}l}{\emph{One slope per benchmark, a difficulty per item}} \\
IRT & 15/0 & 2.5\,$\pm$\,0.4 & -- & -- \\
 & 15/11 & 4.0\,$\pm$\,0.5 & -- & -- \\
Base-model BpB & 15/0 & 11.3\,$\pm$\,1.6 & -- & -- \\
 & 15/11 & 11.0\,$\pm$\,1.4 & -- & -- \\
Instruct-model BpB & 15/0 & 10.6\,$\pm$\,1.7 & -- & -- \\
 & 15/11 & 22.0\,$\pm$\,2.5 & -- & -- \\
\multicolumn{5}{@{}l}{\emph{Single-benchmark IRT}} \\
Benchmark-level IRT & 15/0 & 2.8\,$\pm$\,0.6 & -- & -- \\
IRT & 15/0 & 2.8\,$\pm$\,0.6 & 39\% & 0.46 \\
 & 15/9--11 & 2.8\,$\pm$\,0.6 & 19\% & 0.46 \\
IRT, one slope per benchmark & 15/0 & 2.5\,$\pm$\,0.5 & -- & -- \\
 & 15/9--11 & 2.5\,$\pm$\,0.5 & -- & -- \\
\bottomrule
\end{tabular}

%% file: appendix/audit_details.tex
\section{Benchmark Auditing Details}\label{app:audit}

We drop items that are broken due to a wrong answer key, two valid readings, missing information, a duplicate, or grading that cannot be fixed. A rule screen caught \auditDropScreen{} suspicious or unhelpful items, such as items that no strong model passes, and an item-fit test caught \auditDropMisfit{} whose answers do not rise with capability. Duplicate removal accounted for \auditDropDup{} items, and reference defects in StructEval-T for \auditDropStruct. Grading issues accounted for \auditDropGrading. Two readers judged each item that the screen or the item-fit test flags.

%% file: appendix/rl_details.tex
\section{RL Details}\label{app:rl}

\begin{table}[!htbp]
\centering
\caption{The three rollout settings of a size take the same number of responses per step. RL recipe at each model size; values separated by slashes are for 4, 8 and 16 rollouts per prompt.}
\label{tab:rl-recipe}
\small
\begin{tabular}{lrrrrr}
\toprule
Size & Prompts per step & Responses per step & Learning rate & Steps to 1\% & Prompt pool \\
 & (4 / 8 / 16) & & & (4 / 8 / 16) & \\
\midrule
470M & 192 / 96 / 48 & 768 & $1.4\times10^{-5}$ & 116 / 94 / 74 & 100k \\
1.2B & 416 / 208 / 104 & 1{,}664 & $9.6\times10^{-6}$ & 138 / 117 / 98 & 120k \\
2.1B & 656 / 328 / 164 & 2{,}624 & $8.0\times10^{-6}$ & 124 / 116 / 112 & 191k \\
4.0B & 1{,}024 / 512 / 256 & 4{,}096 & $6.7\times10^{-6}$ & 100 / 103 / 99 & 299k \\
8B & 1{,}648 / 824 / 412 & 6{,}592 & $5.5\times10^{-6}$ & 102 / 104 / 106 & 299k \\
\bottomrule
\end{tabular}
\end{table}

\paragraph{Recipe.} Each RL run starts from the final SFT checkpoint of a ladder model pretrained to 40 tokens per parameter. We run synchronous GRPO~\citep{shao2024deepseekmath} with sampling temperature 1.0 and top-$p$ 0.95, with a generation limit of 8{,}192 new tokens each. The loss is the clipped policy-gradient objective (clip 0.2), averaged over tokens, with no KL penalty and no entropy bonus. Weight decay is 0.01 and gradients are clipped at norm 1.0. We employ dynamic sampling for uninformative batches. Rule-based graders score the math, code, knowledge and instruction-following prompts. An LLM judge scores the chat prompts. It is routed at random between Qwen3.8-Flash-Next~\citep{qwen2026qwen38flashnext} and Qwen3.8-27B~\citep{qwen2026qwen38} due to individual endpoint capacity limits we encountered.

We scaled RL GBS and learning rate by sweeping LR and using a preliminary version of our latent-capability-based scoring as an HPO target. 
We swept the learning rate at 1.2B, 2.1B and 4.0B, at 512 responses per step, and compared runs after 50 steps by their gain in our aggregate capability target on held-out math (GSM8K, MATH-500) and code (MBPP, HumanEval) benchmarks.
Then we downscaled GBS to ensure that small 470M models got a nontrivial number of RL steps (20+). We also reduced LR by 4x from the optimal estimated value to compensate for longer training horizons as well as reduce the risk of unstable RL training. Each final RL run has a budget of 1\% of its model's pretraining and SFT FLOPs, and we scored the saved step nearest to the compute target. At 8B, scores on each run's in-loop validation set fell late in training, so we selected the saved step with the highest in-loop validation capability (measured by ECI-style scoring on validation data disjoint from our evals) at or below 1\%: step 90 (0.85\%) for 4 rollouts per prompt, step 85 (0.78\%) for 8.

Our original power-law fit in the non-embedding parameter count $N_{\mathrm{ne}}$ to the three best rates had an exponent of $-0.55$, and each run uses the fitted rate scaled by $\tfrac14\sqrt{P/512}$, where $P$ is the number of prompts per step at 8 rollouts per prompt (Table~\ref{tab:rl-recipe}). At 470M and 8B which were not swept, the fit is extrapolated.

\paragraph{Data.} We used the same prompt mix for all scales: 46.2\% math, 37.0\% code, 7.5\% chat, 4.6\% instruction following and 4.6\% knowledge. Math prompts come from OpenMathInstruct-2, the GSM8K and MATH training sets, AceReason, Nemotron-Cascade and OpenMathReasoning. Code prompts are about 67k programming problems with unit tests. We note that GSM8K and MATH therefore have direct train/test domain overlap, but not prompt overlap.